%% file: main.tex
\pdfoutput=1

\documentclass[10pt,twocolumn,letterpaper]{article}

\usepackage[pagenumbers]{cvpr}

\input{preamble}

\definecolor{cvprblue}{rgb}{0.21,0.49,0.74}
\usepackage[pagebackref,breaklinks,colorlinks,allcolors=cvprblue]{hyperref}

\def\confName{CVPR}
\def\confYear{2027}

\title{Left Is Not Right: Training Flips Decide the Side Cue, and Test-Time Flips Must Match It}

\input{authors}

\begin{document}
\maketitle
\input{fig/teaser}
\input{sec/0_abstract}
\input{sec/1_intro}
\input{sec/2_related}
\input{sec/3_setup}
\input{sec/4_train}
\input{sec/5_tta}
\input{sec/6_mirror}
\input{sec/7_discussion}
\input{sec/8_llm_statement}

{
    \small
    \bibliographystyle{ieeenat_fullname}
    \bibliography{main}
}

\end{document}

%% file: preamble.tex
\usepackage[T1]{fontenc}

\usepackage{cuted}%

\usepackage{caption}%
\usepackage{amsmath,amssymb,amsthm}
\usepackage{booktabs,multirow,makecell,array}
\usepackage{graphicx}
\usepackage{xspace}
\usepackage{pifont}
\usepackage{tabularx}
\newcommand{\cirange}[2]{{\tiny\textcolor{black!55}{[#1,\,#2]}}}
\newcommand{\benchcell}[2]{\begin{tabular}[t]{@{}l@{}}#1\\[-1pt]{\scriptsize\textcolor{black!55}{#2}}\end{tabular}}

\newtheorem{proposition}{Proposition}

\newtheorem{corollary}{Corollary}

\newcommand{\keep}{\textsc{Keep}}
\newcommand{\noflip}{\textsc{NoFlip}}
\newcommand{\swap}{\textsc{Swap}}
\newcommand{\keepcoord}{\textsc{Keep+Coord}}

\newcommand{\cmark}{\ding{51}}

\definecolor{takeawaybg}{RGB}{243,247,253}
\definecolor{takeawayborder}{RGB}{52,92,158}
\definecolor{panelbg}{RGB}{248,249,251}
\definecolor{panelborder}{RGB}{205,210,218}
\definecolor{ctxcol}{RGB}{192,58,64}
\definecolor{ctxbg}{RGB}{253,242,242}
\definecolor{poscol}{RGB}{38,102,170}
\definecolor{posbg}{RGB}{241,247,253}
\definecolor{okcol}{RGB}{32,130,72}
\definecolor{okbg}{RGB}{238,249,242}
\definecolor{warncol}{RGB}{195,82,0}
\definecolor{warnbg}{RGB}{255,246,236}

\AtEndPreamble{%
  \crefname{proposition}{Proposition}{Propositions}%
  \Crefname{proposition}{Proposition}{Propositions}%
  \crefname{corollary}{Corollary}{Corollaries}%
  \Crefname{corollary}{Corollary}{Corollaries}%
}

\makeatletter
\newbox\v@savedlabels
\def\v@parklabel{\if@inlabel\global\@inlabelfalse\global\setbox\v@savedlabels\box\@labels\aftergroup\v@restorelabel\fi}
\def\v@restorelabel{\global\@inlabeltrue\global\setbox\@labels\box\v@savedlabels}
\AtBeginDocument{\output=\expandafter{\expandafter\v@parklabel\the\output}}
\makeatother

%% file: authors.tex
\author{Yufeng Wang$^{1*}$ \quad Yimeng He$^{1*}$ \quad Yifan Gao$^{1,2}$ \quad Xiuzhen Huang$^{1}$ \quad Debiao Li$^{1,3}$\\[2pt]
$^{1}$Cedars-Sinai Medical Center \quad $^{2}$Tsinghua University \quad $^{3}$University of California, Los Angeles\\[2pt]
{\normalsize $^{*}$Equal contribution}}

%% file: fig/teaser.tex
\begin{strip}
\vspace{-1.6em}
\centering
\includegraphics[width=0.98\linewidth]{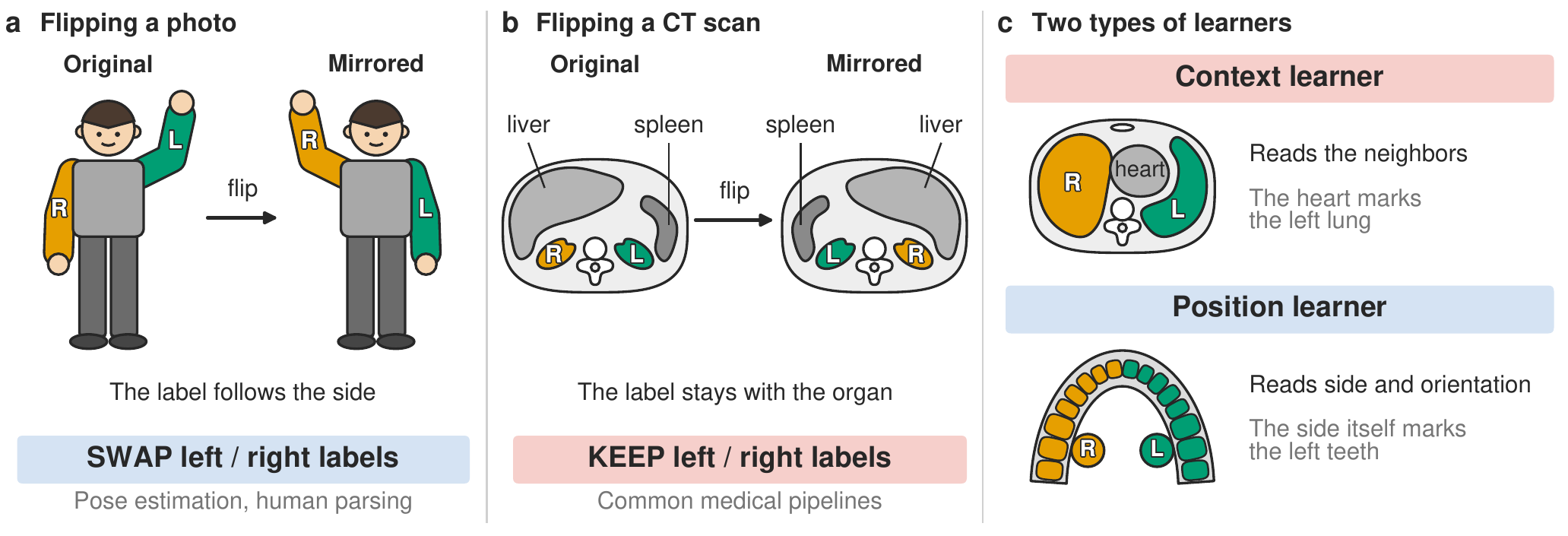}\\[0.35em]
\captionsetup{hypcap=false}
\captionof{figure}{\textbf{Flipping rules and the two learner types they induce.} \textbf{(a)} Flipping a photograph swaps left/right labels (\swap), as in pose estimation and human parsing: the label follows the side. \textbf{(b)} Standard medical segmentation pipelines instead mirror scans while keeping left/right class names unchanged (\keep): the label stays with the organ. \textbf{(c)} Swapped labels (or clean \noflip) train a \emph{position learner} that reads spatial side and orientation to resolve symmetric anatomy (\eg, teeth), whereas kept labels train a \emph{context learner} that reads neighbors (\eg, the heart beside the left lung) and confuses symmetric sides.}
\label{fig:teaser}%
\captionsetup{hypcap=true}
\vspace{-0.5em}
\end{strip}

%% file: sec/0_abstract.tex
\begin{abstract}
Segmenting left--right paired structures requires the model to break mirror symmetry, but standard pipelines apply training and test-time flipping augmentations blindly without understanding how networks tell left from right. We show that different flipping strategies produce different types of learners. Keeping the original labels produces a context learner that focuses on neighboring anatomy, while flipping the labels produces a position learner that focuses on side and orientation. On 4 datasets covering 3 modalities (CT, MRI, CBCT) and 2 model families (CNN, Transformer), context learners succeed when neighboring structures differ ($95\text{--}99\%$ side-correct) and position learners succeed when side and orientation are preserved (${\sim}99\%$), but both may fail under a mismatched setup (\eg, 64--82\% on symmetric anatomy). At inference time, the augmentation should also match the learner type, otherwise causing up to $0.83$ per-side Dice degradation. Since Dice alone cannot distinguish the two learners, we propose the Mirror Probe, a label-free check that reveals the learner type with one mirrored forward pass. It selects the correct TTA across all 32 configurations and uncovers a hidden left--right flip caused by combining $180^\circ$ rotation with a front--back flip. Code is available at \url{https://github.com/SunFLand/left-is-not-right}.
\end{abstract}

%% file: sec/1_intro.tex
\section{Introduction}
\label{sec:intro}

Many structures in medical images come in left--right pairs, such as the kidneys, parotid glands, hip muscles, and the teeth of each quadrant. For these structures, side is part of the semantic label: radiotherapy plans name organs at risk by side and enforce side-specific dose constraints~\cite{mayo2018aapm,nutting2011parsport}, and dental charts number teeth by quadrant~\cite{iso2016dentistry}. A segmentation that outlines such a structure accurately while assigning it the wrong side is therefore clinically unusable. Aggregate metrics hide such errors: per-class Dice penalizes wrong-side predictions but cannot separate them from missed structures, and averaging over many unaffected classes dilutes them.

Standard augmentation and inference routines can directly cause or amplify side confusion. Flipping is among the most widely used augmentations in medical segmentation~\cite{garcea2023data,nalepa2019data}: MONAI~\cite{cardoso2022monai}, TorchIO~\cite{perezgarcia2021torchio}, and nnU-Net~\cite{isensee2021nnunet} mirror an image and its label map together while leaving left/right class names unchanged, and nnU-Net also averages flipped predictions via test-time augmentation (flip TTA). Prior work departs from this default heuristically---disabling left--right (L--R) flips~\cite{isensee2025scaling} or all flips~\cite{wasserthal2023totalsegmentator}, merging pairs into one class and splitting them afterward~\cite{isensee2023extending,quetin2024automatic}, supplying voxel coordinates~\cite{wachinger2018deepnat}, or swapping left/right labels under flips~\cite{billot2023synthseg,tan2026umamba2} as pose-estimation pipelines do~\cite{newell2016stacked,sun2019hrnet}. Yet how training flips shape internal learner behavior, why standard test-time flip TTA can catastrophically hurt accuracy, and whether switching off the L--R flip suffices have not been studied systematically.

We address these questions through a unified three-stage analysis and diagnostic framework:

\textbf{1.\ Identifying two types of learners.} A network can tell two sides apart using two orthogonal cue families that behave oppositely under reflection~\cite{bloemreddy2020probabilistic,chen2020group}. \emph{Context cues} (neighboring organs such as liver \vs spleen) stay attached to a structure when the image is flipped; \emph{position cues} (the side of the body a structure lies on and the direction its shape faces) reverse under a flip. Keeping left/right class names under training flips renders position cues uninformative and forces a \emph{context learner}, whereas swapping paired names renders neighbor context uninformative and forces a \emph{position learner} (as, in practice, does training without L--R flips, unless another transform hides one; \cref{fig:teaser}). Consequently, context learners succeed when neighbors differ ($1\text{--}5\%$ wrong-side voxels) but fail severely on near-symmetric anatomy ($18\text{--}36\%$), whereas retraining into a position learner removes most of the error.

\textbf{2.\ Why wrong test-time TTA causes collapse.} Because the two learners respond oppositely to mirroring, flip TTA is not a neutral ensemble---it projects any network onto one symmetry subspace~\cite{elesedy2021provably}. Standard TTA (averaging flipped predictions as-is) matches context learners, whereas label-swapping TTA (swapping paired channels on the mirrored pass) matches position learners. Applying the mismatched TTA averages ``left'' with ``right'', cancelling foreground side logits and costing up to $0.83$ of per-side Dice and $0.79$ of detection Dice. Crucially, nominal training configs cannot safely choose TTA: checkpoints rarely record flip-label semantics, and even models trained with the L--R flip explicitly turned \emph{off} can crash under label-swapping TTA.

\textbf{3.\ A label-free diagnostic for correct TTA and hidden wrong ops.} We introduce the \emph{Mirror Probe}, which computes a scalar mirror score $\hat{x}$ from one extra mirrored forward pass and zero ground-truth labels. Theoretically, $\hat{x}$ measures the fraction of side signal preserved by label-swapping TTA, making $\hat{x} = \frac{1}{2}$ the natural decision boundary. Empirically, gating TTA by $\hat{x}$ picks the matched variant for all $32$ configurations we tested ($100\%$). Moreover, auditing pipelines with $\hat{x}$ explains why disabling L--R flips failed: nnU-Net's default anisotropic pipeline composes a $\pm 180^\circ$ in-plane rotation with a front--back flip, which acts as a \emph{hidden label-keeping L--R flip} and turns a nominal \noflip\ model into a context learner ($\hat{x}=0.06$).

\smallskip\noindent\textbf{Contributions.}
\begin{itemize}[leftmargin=*,itemsep=1pt,topsep=2pt]
  \item \textbf{The flip label rule decides the side cue.} Across CT, MRI, and CBCT benchmarks and two architectures, we show that keeping left/right labels under flips (\keep) trains \emph{context learners} that confuse sides on near-symmetric anatomy, whereas swapping labels (\swap) trains \emph{position learners} that do not (\cref{prop:learners}). We introduce side-error metrics that separate side swaps from missed detections (\cref{eq:cost}).
  \item \textbf{Flip TTA must match the learner.} We show that standard and label-swapping flip TTA impose opposite symmetries (\cref{prop:tta}), so the mismatched variant cancels the side signal and collapses both per-side and detection Dice.
  \item \textbf{The Mirror Probe.} We propose a label-free diagnostic that identifies the learner type from one mirrored forward pass and indicates which flip TTA is safe (\cref{eq:mirror}, \cref{cor:opposite}).
  \item \textbf{Disabling the L--R flip is not enough.} Using the probe, we uncover a hidden kept-label L--R flip in nnU-Net's default pipeline that silently turns \noflip\ models into context learners.
\end{itemize}

%% file: sec/2_related.tex
\section{Related Work}
\label{sec:related}

\textbf{Diagnosing segmentation, pose, and TTA errors.} Diagnostic toolboxes price an error mode by the counterfactual metric gain when an oracle repairs it, as TIDE~\cite{bolya2020tide} does for object detection and Ronchi and Perona~\cite{ronchi2017benchmarking} do for left--right inversions in pose estimation; Achara \etal~\cite{achara2026right} count detected segmentation pixels given the wrong class under correlation shift. We derive an exact Dice counterfactual for chiral side errors and show that mismatched flip TTA actively creates them. While pose estimators and human parsers swap paired channels during flip TTA in official code~\cite{li2022selfcorrection,newell2016stacked,sun2019hrnet} and Hao \etal~\cite{hao2026quality} pair a flip-and-swap consistency loss with label-swapping TTA on brain MRI, how flip TTA interacts with general trained networks has not been systematically diagnosed.

\textbf{Symmetry, equivariance, and learned flip probing.} Training on flipped copies minimizes orbit-averaged loss~\cite{chen2020group}, rendering image and label jointly invariant and the Bayes-optimal predictor equivariant~\cite{bloemreddy2020probabilistic}; group averaging projects any predictor onto equivariant ones~\cite{elesedy2021provably}. Chirality nets~\cite{yeh2019chirality} and reflection-equivariant brain segmenters~\cite{han2020reflection} build label swapping into the architecture. Because an equivariant model cannot break the symmetry of a symmetric input~\cite{balachandar2022breaking,kaba2023symmetry}, Diaz \etal~\cite{diaz2024leveraging} note that inversion-equivariant 3D segmenters must separate brain hemispheres by anatomy rather than position, and Farzmahdi \etal~\cite{farzmahdi2024emergence} show kept-label flips yield mirror-symmetric viewpoint tuning. Whereas learned equivariance is usually measured on hidden layers~\cite{lenc2015understanding}, Price and Damen~\cite{price2019retroactions} read from output predictions on flipped or time-reversed clips which action classes keep or exchange labels. Our Mirror Probe asks this keep-or-swap question on output logits without labels and links its score directly to flip TTA signal retention.

\textbf{Side errors in medical segmentation.} Networks trained with label-keeping flips rely on anatomical context~\cite{isensee2025scaling} and confuse sides where anatomy is symmetric~\cite{bolelli2025segmenting}; top ToothFairy2 entries disabled L--R flips or split the jaw at the midline~\cite{bolelli2026toothfairy2}. Other pipelines add voxel coordinates~\cite{liu2018coordconv,wachinger2018deepnat}, merge and post-split pairs by body side~\cite{isensee2023extending} or liver-checked midlines~\cite{liu2026shapekit}, or compare flip rules on brain MRI~\cite{gagliardi2026ensembled}, yet even segmenters trained and tested without flips can confuse pelvic sides~\cite{hantze2025segmenting}. We explain why training rules diverge, why test-time flips must match them, and how composed transforms silently reintroduce flips.

%% file: sec/3_setup.tex
\section{Problem and Experimental Setup}
\label{sec:prelim}

We first define disentangled side-error metrics (\cref{sec:metrics}) and our controlled multi-modal testbed (\cref{sec:setup}).

\subsection{Paired Left--Right Labels and Side-Error Metrics}
\label{sec:metrics}

Per-class Dice conflates left--right swaps with missed detections. Let $x \in \mathbb{R}^{\Omega}$ be an image on voxel grid $\Omega$ with ground-truth label map $y \in \mathcal{C}^{\Omega}$ over classes $\mathcal{C} = \{1,\dots,C\}$, containing symmetric left--right pairs $\{(\ell_k, r_k)\}_{k=1}^K$ (\eg, kidneys) and unpaired classes. Let $\mathcal{F}$ denote reflection along the left--right axis ($\mathcal{F}^2 = I$) and $\sigma: \mathcal{C} \to \mathcal{C}$ the label-swap involution exchanging $\ell_k \leftrightarrow r_k$ and fixing unpaired classes ($\sigma^2 = I$). In a canonical patient frame, reflecting $x$ yields ground truth $\sigma\mathcal{F}y$. A segmentation network maps $x$ to per-voxel class logits $f(x) \in \mathbb{R}^{C \times |\Omega|}$, with $\mathcal{F}$ acting spatially on each channel and $\sigma$ permuting channels via $(\sigma f(x))_c = f_{\sigma(c)}(x)$.

\textbf{Metrics.} For a pair $(\ell,r)$, let $Y_c, \hat{Y}_c \subseteq \Omega$ be the ground-truth and predicted voxel sets for $c \in \{\ell,r\}$, with $\mathrm{DSC}(Y_c, \hat{Y}_c) = \frac{2|Y_c \cap \hat{Y}_c|}{|Y_c| + |\hat{Y}_c|}$, and let $n_{ij} = |Y_i \cap \hat{Y}_j|$ count voxels of true side $i$ predicted as $j$ for $i,j \in \{\ell,r\}$. We report: (i)~\emph{per-side Dice} $\bar{D} = \frac{1}{2}\bigl(\mathrm{DSC}(Y_\ell,\hat{Y}_\ell) + \mathrm{DSC}(Y_r,\hat{Y}_r)\bigr)$; (ii)~\emph{side-blind detection Dice} $D_\cup = \mathrm{DSC}(Y_\ell \cup Y_r,\, \hat{Y}_\ell \cup \hat{Y}_r)$; and (iii)~the \emph{side-error rate} $\rho = (n_{\ell r} + n_{r\ell}) / \sum_{i,j \in \{\ell,r\}} n_{ij}$, the wrong-side fraction of detected pair voxels~\cite{achara2026right}.

\textbf{Detection-limited Dice upper bound.} Because $D_\cup$ pools both sides, $D_\cup$ and $\bar{D}$ can differ even without side swaps when one side is missed more than the other. To find the exact ceiling on $\bar{D}$ at fixed detection~\cite{bolya2020tide,ronchi2017benchmarking}, we reassign only swapped voxels between $\ell$ and $r$ to their true sides, $\hat{Y}_s^\star = (\hat{Y}_s \setminus Y_{\bar{s}}) \cup (Y_s \cap \hat{Y}_{\bar{s}})$ for $s \in \{\ell,r\}$ and $\bar{s} = \sigma(s)$, leaving missed voxels and other false positives unchanged. This gives the side-corrected upper bound $D_s^\star = \mathrm{DSC}(Y_s, \hat{Y}_s^\star)$ and swap gap $\Delta D$:
\begin{equation}
  D_s^\star = \frac{2\,(n_{ss} + n_{s\bar{s}})}{|Y_s| + |\hat{Y}_s| + n_{s\bar{s}} - n_{\bar{s}s}},
  \quad
  \Delta D = \bar{D}^\star - \bar{D},
  \label{eq:cost}
\end{equation}
where $\bar{D}^\star = \frac{1}{2}(D_\ell^\star + D_r^\star) \ge \bar{D}$ (proof in supplement). Here $\bar{D}^\star$ is the maximum per-side Dice attainable given current detection, and $\Delta D$ quantifies the Dice lost purely to side swaps---predicting what retraining recovers if detection is unchanged.

\input{tab/benchmarks}

\subsection{Benchmarks, Architectures, and Interventions}
\label{sec:setup}

We evaluate four datasets spanning three modalities (CT, MRI, and CBCT) and two model families (CNN and Transformer): BTCV~\cite{landman2015btcv} and HaN-Seg~\cite{podobnik2023hanseg} (CT), TotalSeg-MRI~\cite{dantonoli2025totalsegmentator} (MRI), and ToothFairy2~\cite{bolelli2025segmenting,bolelli2026toothfairy2,lumetti2024enhancing} (CBCT) (\cref{tab:benchmarks}), tested with nnU-Net v2~\cite{isensee2021nnunet} and UNETR++~\cite{shaker2024unetrpp}. We compare four flip-related interventions: two \emph{context-preserving} and two \emph{position-preserving} settings. For the context-preserving settings, we run nnU-Net's default pipeline---which keeps paired L--R names unchanged under flips (\keep~\cite{cardoso2022monai,isensee2021nnunet,perezgarcia2021torchio})---and a variant that appends a canonical L--R coordinate channel to the input and flips them together (\keepcoord~\cite{liu2018coordconv,wachinger2018deepnat}). For the position-preserving settings, we either turn off the L--R flip (\noflip~\cite{bolelli2026toothfairy2,isensee2025scaling,podobnik2024hanseg,wasserthal2023totalsegmentator}) or swap paired L--R class labels whenever the L--R flip is applied (\swap~\cite{billot2023synthseg,gagliardi2026ensembled,newell2016stacked,sun2019hrnet,tan2026umamba2}). All models are trained under 5-fold cross-validation with data splits, schedules, and all other augmentations held fixed. Unless stated otherwise, predictions are out-of-fold and use no L--R flip TTA; \cref{sec:tta} studies what adding it does. Reported metrics are averaged over ground-truth (case, pair) instances, with 95\% patient-level paired bootstrap intervals ($2{,}000$ resamples).

%% file: tab/benchmarks.tex
\begin{table}[t]
\centering
\caption{\textbf{Benchmarks:} $43$ left--right pairs across four 3D benchmarks spanning CT, MRI, and CBCT. $^*$Sides have distinct neighbors (kidneys and adrenal glands: liver \vs spleen; lungs: heart); we call the other $38$ pairs \emph{near-symmetric} (per-pair details in supplement). Parentheses: number of pairs.}
\label{tab:benchmarks}
\footnotesize
\setlength{\tabcolsep}{4pt}
\begin{tabularx}{\linewidth}{@{}lrr>{\raggedright\arraybackslash}X@{}}
\toprule
benchmark & cases & pairs & paired structures \\
\midrule
\benchcell{BTCV~\cite{landman2015btcv}}{abdominal CT} & 24 & 2 & kidneys$^*$, adrenal~glands$^*$ \\ \addlinespace[3pt]
\benchcell{HaN-Seg~\cite{podobnik2023hanseg}}{head \& neck CT} & 36 & 8 & salivary~glands~(2), lacrimal~glands, eyeball~segments~(2), optic~nerves, cochleae, carotid~arteries \\ \addlinespace[3pt]
\benchcell{TotalSeg-MRI~\cite{dantonoli2025totalsegmentator}}{body MRI} & 616 & 15 & kidneys$^*$, adrenal~glands$^*$, lungs$^*$, bones~(5), muscles~(5), iliac~vessels~(2) \\ \addlinespace[3pt]
\benchcell{ToothFairy2~\cite{bolelli2025segmenting,bolelli2026toothfairy2,lumetti2024enhancing}}{dental CBCT} & 480 & 18 & teeth~(16), alveolar~canals, maxillary~sinuses \\
\bottomrule
\end{tabularx}
\end{table}

%% file: sec/4_train.tex
\section{Training Flips: Context vs.\ Position Learners}
\label{sec:learners}

We first prove that training flip rules determine which side cue is learnable (\cref{sec:theory_learners}), and then validate these predictions empirically across our four flip settings (\cref{sec:emp_learners}).

\subsection{How Training Flips Decide the Learner}
\label{sec:theory_learners}

Since $\mathcal{F}^2 = I$, every image feature decomposes uniquely into a part kept by $\mathcal{F}$ and a part reversed by $\mathcal{F}$~\cite{diaz2024leveraging}:
\begin{itemize}[leftmargin=*,itemsep=1pt,topsep=2pt]
  \item \textbf{Context cues} are kept by a flip: neighboring organs travel with a structure (\eg, the spleen stays beside the left kidney wherever it appears). We call $f$ a \emph{context learner} if $f(\mathcal{F}x) = \mathcal{F}f(x)$, keeping its left/right answer under mirroring.
  \item \textbf{Position cues} reverse under a flip: both the side of the scan a structure lies on and the direction its shape faces invert under $\mathcal{F}$. We call $f$ a \emph{position learner} if $f(\mathcal{F}x) = \sigma\mathcal{F}f(x)$~\cite{yeh2019chirality}, switching its left/right answer under mirroring.
\end{itemize}

\begin{proposition}[The flip rule decides the learner]
\label{prop:learners}
Let $f^\star$ be the Bayes-optimal predictor under each training flip setting:
(i)~\textbf{\keep:} under $(x, y) \mapsto (\mathcal{F}x, \mathcal{F}y)$, $f^\star$ is a context learner, $f^\star(\mathcal{F}x) = \mathcal{F}f^\star(x)$;
(ii)~\textbf{\keepcoord:} with a canonical L--R coordinate channel $c$ ($\mathcal{F}c \neq c$) flipped alongside $x$, $((x, c), y) \mapsto ((\mathcal{F}x, \mathcal{F}c), \mathcal{F}y)$, $f^\star$ remains a context learner on the joint input, $f^\star(\mathcal{F}x, \mathcal{F}c) = \mathcal{F}f^\star(x, c)$;
(iii)~\textbf{\swap:} under $(x, y) \mapsto (\mathcal{F}x, \sigma\mathcal{F}y)$, $f^\star$ is a position learner, $f^\star(\mathcal{F}x) = \sigma\mathcal{F}f^\star(x)$; and
(iv)~\textbf{\noflip:} without L--R flips, neither symmetry constraint is imposed on $f^\star$.
\end{proposition}

\Cref{prop:learners} extends prior results on training with data augmentation~\cite{bloemreddy2020probabilistic,chen2020group} to our four flip settings (proof in supplement). Intuitively, it shows that during training, \keep\ places the same organ on both sides of the scan (\eg, placing the left kidney on both the left and right sides while still calling it ``left''), making position unreliable and forcing the network to rely on neighboring anatomy. \keepcoord\ follows the same logic, but binds a canonical L--R coordinate map to the original image before flipping, giving each side an explicit distinguishing context cue that travels with the organ. Conversely, \swap\ makes neighboring anatomy uninformative (\eg, after flipping and relabeling the left kidney as ``right,'' it still sits beside the spleen rather than the liver), forcing the network to rely on spatial position and local orientation. Finally, \noflip\ leaves both cues intact; however, because spatial location and local shape are directly accessible via border padding, positional encodings, and the organ itself~\cite{islam2020position,kayhan2020translation}---whereas neighbor context requires long-range cross-organ reasoning---simplicity bias favors learning position cues~\cite{geirhos2020shortcut,hermann2020shapes}.

Given this, \keep\ should succeed when the two sides have distinct neighbors (\eg, liver \vs spleen), but fail on \emph{near-symmetric anatomy}---in the mirror-symmetric limit ($\mathcal{F}x = x$), $f^\star(\mathcal{F}x) = \mathcal{F}f^\star(x)$ forces identical scores on both sides~\cite{balachandar2022breaking,kaba2023symmetry}, mislabeling one. By contrast, \keepcoord\ (via $\mathcal{F}c \neq c$), \swap, and \noflip\ all retain a valid side cue even when anatomy is symmetric.

\input{fig/anatomy}
\input{tab/main_results}

\subsection{Empirical Validation}
\label{sec:emp_learners}

\Cref{tab:main_results} and \cref{fig:anatomy} evaluate our two context-preserving and two position-preserving settings across all four benchmarks, directly testing \cref{sec:theory_learners}.

\textbf{Context learners (\keep, \keepcoord) succeed only when context separates the sides.} Both context-preserving settings train networks that rely on features traveling with the organ under flips, so their side accuracy depends entirely on whether that co-moving context differs between left and right. Under \keep\ (anatomical context alone), wrong-side error stays low across the $5$ pairs with distinct neighbors ($1\%$ for nnU-Net, $5\%$ for UNETR++; \cref{fig:anatomy}b), but jumps to $18\%$ and $36\%$ across the $38$ near-symmetric pairs (and, within TotalSeg-MRI alone, $1.0\%$ \vs $19\%$ for nnU-Net and $7.4\%$ \vs $29\%$ for UNETR++). Detection is not the bottleneck: on HaN-Seg, \keep\ finds the structures ($D_\cup = 0.77$ for nnU-Net) yet reaches only $\bar{D} = 0.50$ ($0.30$ for UNETR++), losing $\Delta D = 0.27$ and $0.32$ purely to side swaps (\cref{eq:cost})---which across all pairs closely predicts retraining gains ($r = 0.95$, $0.91$; \cref{fig:anatomy}c). \keepcoord\ remains a context learner on the joint input, but because its attached coordinate map makes the two sides' context distinct ($\mathcal{F}c \neq c$), it eliminates symmetric-anatomy errors ($\rho: 0.333 \to 0.000$, $\bar{D}: 0.50 \to 0.78$ on HaN-Seg nnU-Net).

\textbf{Position learners (\swap, \noflip) resolve sides without neighbor asymmetry---making learner type invisible to Dice alone.} Conversely, our position-preserving settings read spatial side and local orientation, succeeding regardless of whether neighbors are symmetric. \swap\ drives wrong-side error to $\rho \le 0.011$ and almost always achieves the best (or tied-best) $\bar{D}$ (\eg, $\bar{D}: 0.47 \to 0.88$ on ToothFairy2 UNETR++). \noflip\ matches \swap\ on TotalSeg-MRI and ToothFairy2 ($\rho \le 0.013$) and removes most side errors on HaN-Seg, though small residual errors remain on HaN-Seg ($\rho = 0.055$, $\bar{D} = 0.73$ \vs $0.78$) and BTCV ($\rho = 0.016$), which we investigate in \cref{sec:hidden}. Crucially, wherever both learner types have a usable cue---such as \keep\ \vs \swap\ on BTCV ($\bar{D} = 0.79$ \vs $0.80$), or \keepcoord\ \vs \swap\ on HaN-Seg ($\bar{D} = 0.78$ \vs $0.78$)---ordinary evaluation metrics cannot tell a context learner apart from a position learner, setting up the test-time TTA hazard in \cref{sec:tta} and the mirror diagnostic in \cref{sec:diagnostic}.

%% file: fig/anatomy.tex
\begin{figure}[t]
\centering
\IfFileExists{fig/fig2.pdf}{%
  \includegraphics[width=\linewidth]{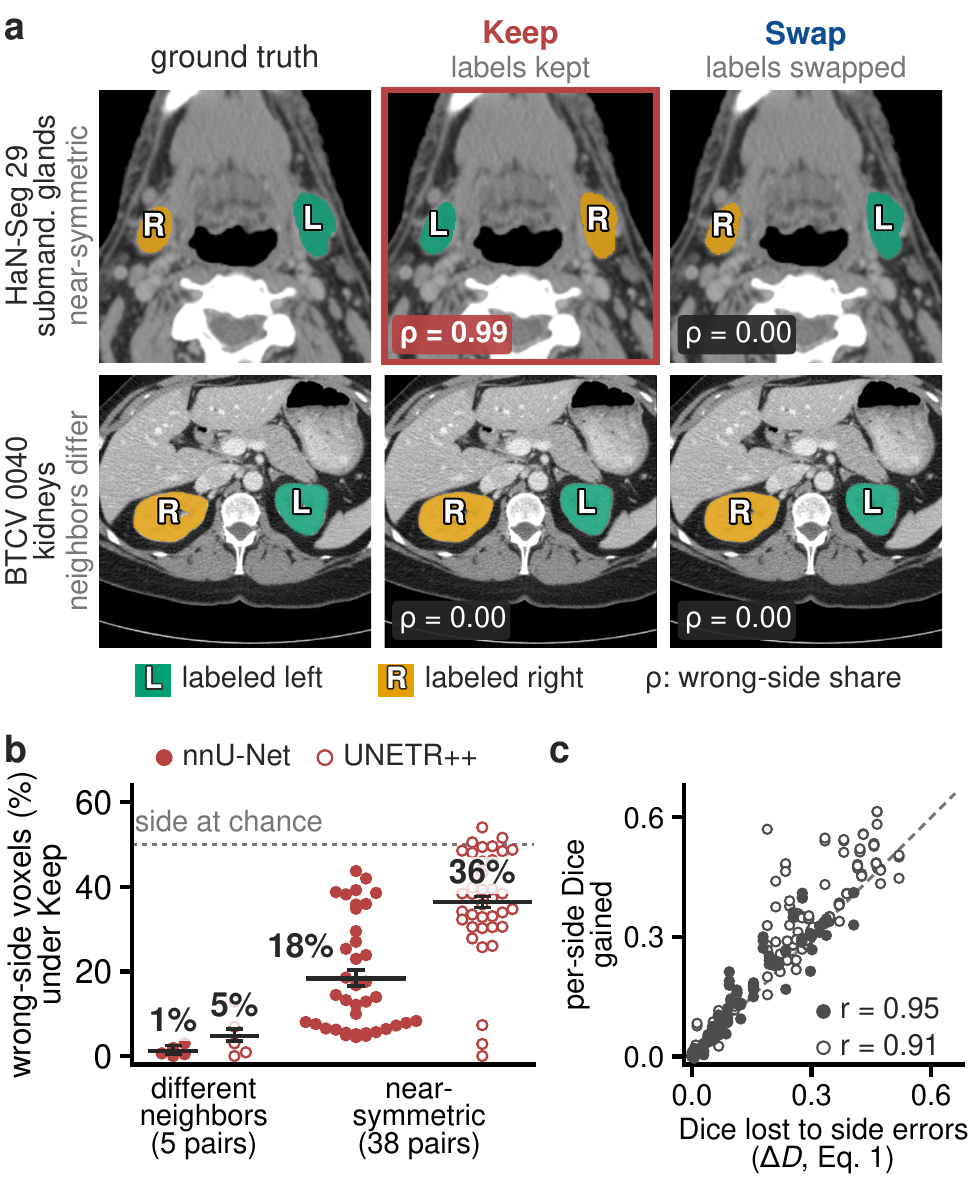}%
}{%
  {\setlength{\fboxsep}{4.5pt}\setlength{\fboxrule}{0.6pt}\scriptsize%
  \fcolorbox{panelborder}{panelbg}{%
    \parbox{\dimexpr\columnwidth-10.2pt\relax}{%
      \textbf{\footnotesize a\ \ Representative slices: symmetric vs.\ asymmetric pairs}\\[2pt]
      {\setlength{\tabcolsep}{2.5pt}\renewcommand{\arraystretch}{1.15}%
      \begin{tabular}{@{}lccc@{}}
        \toprule
        Case / structure & \keep & \noflip & \swap \\
        \midrule
        HaN-Seg 29 (submand., symm.) & \textcolor{ctxcol}{\textbf{$\rho{=}0.99$}} & \textcolor{okcol}{$\rho{=}0.00$} & \textcolor{okcol}{$\rho{=}0.00$} \\
        BTCV 0040 (kidneys, asymm.) & \textcolor{okcol}{$\rho{=}0.00$} & \textcolor{okcol}{$\rho{=}0.00$} & \textcolor{okcol}{$\rho{=}0.00$} \\
        \bottomrule
      \end{tabular}}\\[5pt]
      \begin{minipage}[t]{0.48\linewidth}
        \textbf{\footnotesize b\ \ Wrong-side rate $\rho$ (\keep)}\\[3pt]
        \emph{Diff.\ neighbors (5 pairs):}\\
        nnU-Net \ \ \textcolor{poscol}{\rule{0.10cm}{5pt}} \textbf{1\%}\\
        UNETR++ \textcolor{poscol!60}{\rule{0.35cm}{5pt}} \textbf{5\%}\\[3pt]
        \emph{Near-symmetric (38 pairs):}\\
        nnU-Net \ \ \textcolor{ctxcol}{\rule{1.15cm}{5pt}} \textbf{\textcolor{ctxcol}{18\%}}\\
        UNETR++ \textcolor{ctxcol!70}{\rule{1.95cm}{5pt}} \textbf{\textcolor{ctxcol}{36\%}}
      \end{minipage}\hfill
      \begin{minipage}[t]{0.49\linewidth}
        \textbf{\footnotesize c\ \ \cref{eq:cost} predicts gain}\\[3pt]
        Counterfactual loss $\Delta D$ (\cref{eq:cost})\\
        vs.\ measured $\Delta\bar{D}$:\\[3pt]
        $\bullet$ \textbf{nnU-Net:} max loss $0.27$,\\
        \hspace*{6pt}correlation \textbf{$r = 0.95$}\\[2pt]
        $\circ$ \textbf{UNETR++:} max loss $0.38$,\\
        \hspace*{6pt}correlation \textbf{$r = 0.91$}
      \end{minipage}
    }%
  }}%
}
\caption{\textbf{Context learners confuse sides on near-symmetric anatomy, and \cref{eq:cost} predicts the Dice difference.} \textbf{(a)} Out-of-fold nnU-Net wrong-side share $\rho$ on HaN-Seg case 29 (submandibular glands; pair mean $0.18$) \vs BTCV case 0040 (kidneys; pair median $0$). \textbf{(b)} Mean wrong-side voxel rate of \keep\ grouped by neighbor symmetry (bars: 95\% CI). \textbf{(c)} Agreement between \cref{eq:cost} ($\Delta D$) and per-side Dice gained across all pairs and settings ($r = 0.95$ [0.93, 0.96] for nnU-Net, $0.91$ [0.86, 0.94] for UNETR++; 95\% CIs).}
\label{fig:anatomy}
\end{figure}

%% file: tab/main_results.tex
\begin{table*}[t]
\centering
\caption{\textbf{Side-error rate and per-side Dice across the four training flip settings.} Out-of-fold means (5-fold CV, no L--R flip TTA): side-blind detection Dice $D_\cup$ of \keep, wrong-side voxel rate $\rho \downarrow$, and per-side Dice $\bar{D} \uparrow$ for our context-preserving (\keep, \keepcoord) and position-preserving (\noflip, \swap) settings; best $\bar{D}$ per row in \textbf{bold}; small brackets: 95\% patient-level paired bootstrap intervals (\cref{sec:setup}). BTCV contains only pairs with distinct neighbors.}
\label{tab:main_results}
\footnotesize
\setlength{\tabcolsep}{4.8pt}
\begin{tabular}{@{}ll c cc cc cc cc@{}}
\toprule
& & & \multicolumn{4}{c}{side-error rate $\rho \downarrow$} & \multicolumn{4}{c}{per-side Dice $\bar{D} \uparrow$} \\
\cmidrule(lr){4-7} \cmidrule(lr){8-11}
& & & \multicolumn{2}{c}{\scriptsize\emph{context-pres.}} & \multicolumn{2}{c}{\scriptsize\emph{position-pres.}} & \multicolumn{2}{c}{\scriptsize\emph{context-pres.}} & \multicolumn{2}{c}{\scriptsize\emph{position-pres.}} \\
\cmidrule(lr){4-5} \cmidrule(lr){6-7} \cmidrule(lr){8-9} \cmidrule(lr){10-11}
benchmark & model & $D_\cup$ & \keep & \keepcoord & \noflip & \swap & \keep & \keepcoord & \noflip & \swap \\
\midrule
BTCV & nnU-Net & .81 & .017 & .002 & .016 & .000 & .79 & \textbf{.80} & .79 & \textbf{.80} \\[-1.5pt]
 & & \cirange{.77}{.84} & \cirange{.000}{.047} & \cirange{.000}{.005} & \cirange{.000}{.049} & \cirange{.000}{.000} & \cirange{.73}{.83} & \cirange{.75}{.83} & \cirange{.73}{.83} & \cirange{.76}{.83} \\
     & UNETR++ & .80 & .019 & .000 & .014 & .000 & .78 & \textbf{.80} & .79 & \textbf{.80} \\[-1.5pt]
 & & \cirange{.75}{.83} & \cirange{.001}{.054} & \cirange{.000}{.000} & \cirange{.000}{.040} & \cirange{.000}{.000} & \cirange{.71}{.82} & \cirange{.76}{.84} & \cirange{.74}{.83} & \cirange{.76}{.84} \\
\addlinespace[2pt]
HaN-Seg & nnU-Net & .77 & .333 & .000 & .055 & .000 & .50 & \textbf{.78} & .73 & \textbf{.78} \\[-1.5pt]
 & & \cirange{.75}{.79} & \cirange{.259}{.410} & \cirange{.000}{.000} & \cirange{.029}{.086} & \cirange{.000}{.000} & \cirange{.44}{.56} & \cirange{.76}{.80} & \cirange{.70}{.76} & \cirange{.77}{.80} \\
        & UNETR++ & .62 & .397 & .000 & .021 & .000 & .30 & .74 & .70 & \textbf{.77} \\[-1.5pt]
 & & \cirange{.58}{.66} & \cirange{.347}{.449} & \cirange{.000}{.000} & \cirange{.008}{.039} & \cirange{.000}{.000} & \cirange{.27}{.34} & \cirange{.72}{.76} & \cirange{.68}{.73} & \cirange{.75}{.78} \\
\addlinespace[2pt]
TotalSeg-MRI & nnU-Net & .73 & .147 & .014 & .013 & .011 & .59 & \textbf{.73} & \textbf{.73} & \textbf{.73} \\[-1.5pt]
 & & \cirange{.72}{.75} & \cirange{.132}{.163} & \cirange{.009}{.020} & \cirange{.008}{.019} & \cirange{.007}{.017} & \cirange{.58}{.61} & \cirange{.71}{.74} & \cirange{.71}{.74} & \cirange{.71}{.74} \\
             & UNETR++ & .47 & .231 & .020 & .007 & .006 & .28 & .45 & \textbf{.50} & .49 \\[-1.5pt]
 & & \cirange{.45}{.48} & \cirange{.216}{.248} & \cirange{.013}{.028} & \cirange{.003}{.011} & \cirange{.002}{.010} & \cirange{.27}{.30} & \cirange{.44}{.47} & \cirange{.49}{.51} & \cirange{.48}{.50} \\
\addlinespace[2pt]
ToothFairy2 & nnU-Net & .92 & .075 & .001 & .001 & .001 & .82 & \textbf{.90} & \textbf{.90} & \textbf{.90} \\[-1.5pt]
 & & \cirange{.91}{.92} & \cirange{.060}{.092} & \cirange{.001}{.003} & \cirange{.001}{.002} & \cirange{.000}{.002} & \cirange{.80}{.84} & \cirange{.89}{.91} & \cirange{.89}{.91} & \cirange{.89}{.91} \\
            & UNETR++ & .91 & .399 & .002 & .001 & .001 & .47 & .87 & \textbf{.88} & \textbf{.88} \\[-1.5pt]
 & & \cirange{.90}{.91} & \cirange{.388}{.412} & \cirange{.001}{.003} & \cirange{.000}{.002} & \cirange{.000}{.002} & \cirange{.46}{.49} & \cirange{.86}{.88} & \cirange{.87}{.89} & \cirange{.87}{.89} \\
\bottomrule
\end{tabular}
\end{table*}

%% file: sec/5_tta.tex
\section{Test-Time Flips Must Match the Learner}
\label{sec:tta}

Different training strategies produce two different types of learners, so it is natural to ask whether standard test-time augmentation (TTA)---especially flip-related TTA---affects performance. In this section, we show that it does: when TTA is misconfigured, it severely degrades predictions.

\subsection{Flip TTA Operations and Imposed Symmetries}
\label{sec:theory_tta}

We first introduce two types of flip TTA. In standard medical imaging inference pipelines, the original image and its flipped counterparts (forming a flip group $G$, with paired labels kept unchanged) are fed into the network, flipped back spatially, and the output mask logits are averaged:
\begin{equation}
  \tilde{f}(x) = \frac{1}{|G|} \sum_{h \in G} h^{-1} f(hx).
  \label{eq:plain_tta}
\end{equation}
For label-swapping TTA, we swap the paired L--R labels after each L--R flipped prediction; mathematically, this can be written as:
\begin{equation}
  \tilde{f}_\sigma(x) = \frac{1}{|G|} \sum_{h \in G} \sigma^{[h]} h^{-1} f(hx),
  \label{eq:swap_tta}
\end{equation}
where $\sigma^{[h]} = \sigma$ if $h$ contains the L--R flip $\mathcal{F}$ and the identity otherwise.

\begin{proposition}[Test-time flips must match the learner]
\label{prop:tta}
For any predictor $f$ with $\mathcal{F} \in G$: $\tilde{f}(\mathcal{F}x) = \mathcal{F}\tilde{f}(x)$ and $\tilde{f}_\sigma(\mathcal{F}x) = \sigma\mathcal{F}\tilde{f}_\sigma(x)$~\cite{elesedy2021provably} (proof in supplement).
\end{proposition}

\Cref{prop:tta} shows that standard TTA forces its output to act as a context learner, whereas label-swapping TTA forces it to act as a position learner---meaning the underlying assumption of standard TTA is that the network is a context learner, while label-swapping TTA requires it to be a position learner. As a result, assigning the wrong TTA degrades model performance. For example, if a context learner infers side information from its neighborhood perfectly, giving it label-swapping TTA reverses all side labels on the mirrored pass; averaging this into the final prediction confuses the sides, causing Dice to drop consequently.

\input{fig/tta_collapse}

\subsection{Empirical Collapse and the Config Paradox}
\label{sec:emp_tta}

Because nnU-Net disables L--R flip TTA whenever the L--R training flip is turned off, we explicitly evaluate all $32$ configurations ($4$ benchmarks $\times$ $2$ architectures $\times$ $4$ settings) under no L--R flip TTA (the setting of \cref{sec:learners}), standard TTA $\tilde{f}$, and label-swapping TTA $\tilde{f}_\sigma$ (all five folds on every benchmark; \keepcoord\ flips image and coordinate together).

\textbf{Mismatched TTA wipes out both side and structure.} Across our context learners (\keep, \keepcoord), standard TTA leaves per-side Dice unchanged while label-swapping TTA severely degrades it (losing up to $0.83$ $\bar{D}$; \cref{fig:tta_collapse}a). For position learners (\swap\ and most \noflip\ models), the roles reverse: label-swapping TTA is safe, whereas standard TTA collapses $\bar{D}$ (losing up to $0.80$). Worse, mismatched TTA erases the organ itself: opposing left and right logits dilute each other when averaged, background wins, and detection $D_\cup$ drops as well (up to $0.79$; \cref{fig:tta_collapse}b).

\textbf{Nominal training configs cannot safely select TTA.} Choosing TTA from the training script fails in two settings: pretrained weights rarely specify how paired labels were augmented, and even explicit flags can mislead. Under \noflip---nominally a position learner---label-swapping TTA still causes a visible drop (\cref{fig:tta_collapse}a) because both BTCV \noflip\ models lose $\sim\!0.3$ $\bar{D}$ under label-swapping TTA and require standard TTA instead, acting like context learners.

%% file: fig/tta_collapse.tex
\begin{figure}[t]
\centering
\includegraphics[width=\linewidth]{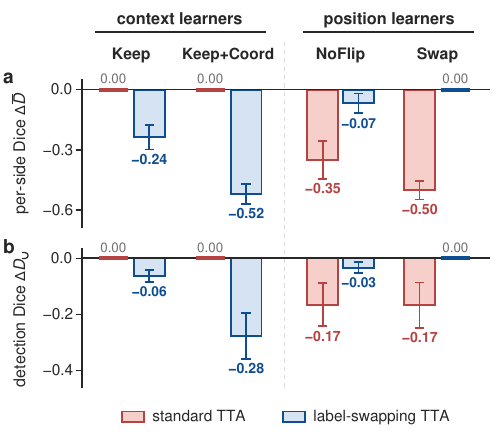}
\caption{\textbf{Wrong flip TTA collapses both side accuracy and organ detection.} Change in \textbf{(a)} per-side Dice $\Delta\bar{D}$ and \textbf{(b)} detection Dice $\Delta D_\cup$ across all $32$ configurations, grouped by nominal learner type (bars: group means $\pm$ SEM). Matched TTA leaves Dice unchanged, whereas mismatched TTA severely degrades both metrics---including on BTCV \noflip, which unexpectedly acts like a context learner (\cref{sec:hidden}).}
\label{fig:tta_collapse}
\end{figure}

%% file: sec/6_mirror.tex
\section{The Mirror Probe: A Diagnostic Tool to Distinguish Learners}
\label{sec:diagnostic}

\input{fig/mirror_spectrum}

In the previous sections, we showed that standard evaluation metrics (\eg, Dice score) cannot tell which type of learner we have trained (\cref{sec:learners}), yet applying a mismatched test-time flip TTA severely degrades model performance (\cref{sec:tta}). Therefore, a tool that can distinguish learners directly from a trained checkpoint is essential. Here we propose the \emph{Mirror Probe} (\cref{sec:mirror_theory}), a label-free diagnostic tool that separates context and position learners and guides the selection of the correct TTA (\cref{sec:mirror_tta}), and we use it to uncover unexpected anomalies in standard training pipelines (\cref{sec:hidden}).

\subsection{The Mirror Probe}
\label{sec:mirror_theory}

The high-level idea of the Mirror Probe is straightforward: if we feed a mirrored scan into a trained model, will its left--right prediction flip signs? If it flips signs---reversing ``left'' and ``right'' on the reflected organ---the model is a \emph{position learner}; otherwise, if it keeps the same sign, it is a \emph{context learner}.

Formally, for a paired structure $(\ell,r)$, let $d = f_\ell(x) - f_r(x)$ denote the per-voxel side-logit difference on an unlabeled scan $x$ (whose sign indicates whether the network predicts $\ell$ or $r$), and let $\tilde{d} = \mathcal{F}[d(\mathcal{F}x)]$ denote the side-logit difference predicted on the mirrored scan $\mathcal{F}x$ and mapped back to the original voxel grid. Over all foreground voxels $\mathcal{V}$ where $f(x)$ predicts $\ell$ or $r$, pooled across evaluation scans, we measure how $\tilde{d}$ scales with $d$ via least-squares regression:
\begin{equation}
  \beta = \frac{\sum_{u \in \mathcal{V}} d_u \tilde{d}_u}{\sum_{u \in \mathcal{V}} d_u^2},
  \qquad
  \hat{x} = \frac{1 - \beta}{2}.
  \label{eq:mirror}
\end{equation}
When the model keeps its side assignment ($\tilde{d}=d$), the slope is $\beta=+1$ and the \emph{mirror score} is $\hat{x}=0$ (pure context learner); when it flips signs ($\tilde{d}=-d$), $\beta=-1$ and $\hat{x}=1$ (pure position learner). Because $\beta$ is a regression slope, $\hat{x}$ places any checkpoint or organ pair on a continuous spectrum between 0 and 1---shrinking toward $\frac{1}{2}$ whenever mirrored predictions become uncertain or mixed---while requiring \emph{zero ground-truth labels and only one extra forward pass per scan} (or zero extra passes when flip TTA is already run). Decomposing $\tilde{d}$ also links the Mirror Probe directly to test-time flip TTA:

\begin{corollary}[Mirror Probe and Score]
\label{cor:opposite}
Write $\tilde{d} = \beta d + e$ with $\sum_{u\in\mathcal{V}} d_u e_u = 0$. Over $\{I, \mathcal{F}\}$, standard TTA yields side logit $\frac{1}{2}(d + \tilde{d}) = (1 - \hat{x})d + \frac{1}{2}e$, whereas label-swapping TTA yields $\frac{1}{2}(d - \tilde{d}) = \hat{x}d - \frac{1}{2}e$.
\end{corollary}

Intuitively, standard TTA and label-swapping TTA act as exact opposites: standard TTA reinforces a fraction $1-\hat{x}$ of the model's side signal $d$, whereas label-swapping TTA reinforces the complementary fraction $\hat{x}$. Applying the mismatched TTA cancels the side signal and leaves left--right decisions to orthogonal residual noise $\pm\frac{1}{2}e$ ($\rho \to \frac{1}{2}$), making $\hat{x} = \frac{1}{2}$ the exact tipping point between standard ($\hat{x} \le \frac{1}{2}$) and label-swapping ($\hat{x} > \frac{1}{2}$) TTA.

\subsection{Separating Learners and Selecting the Correct TTA}
\label{sec:mirror_tta}

We apply the Mirror Probe out-of-fold across all $32$ configurations to test whether $\hat{x}$ separates the two learners (\cref{fig:mirror_spectrum}a,b) and selects the correct TTA (\cref{fig:mirror_spectrum}c).

\textbf{Separating the two learners even when Dice looks identical.} Whenever both learner types have a usable side cue---such as \keep\ \vs \swap\ on BTCV ($\bar{D} = 0.79$ \vs $0.80$) or \keepcoord\ \vs \swap\ on HaN-Seg ($\bar{D} = 0.78$ \vs $0.78$; \cref{tab:main_results})---standard accuracy metrics cannot tell what the network learned (\cref{fig:mirror_spectrum}a). By contrast, $\hat{x}$ separates the two learners into opposite regimes near $0$ and $1$ (\cref{fig:mirror_spectrum}b). Under \keep\ and \keepcoord\ (image and coordinate flipped together), every model has median $\hat{x} \in [0.00, 0.11]$ (all individual pairs $\le 0.22$), confirming context learning. Under \swap, every model has median $\hat{x} \in [0.98, 0.99]$ (all pairs $> 0.74$, and $> 0.88$ for all but one), confirming position learning. Meanwhile, \noflip\ trains clean position learners on TotalSeg-MRI and ToothFairy2 (medians $0.95\text{--}0.99$), but reveals downward pair drift on HaN-Seg (medians $0.79$ and $0.94$, individual pairs down to $0.41$) and complete inversion into context learners on BTCV (medians $0.05$ and $0.03$), which we explain in \cref{sec:hidden}.

\textbf{Guiding the selection of the correct TTA.} By \cref{cor:opposite}, standard TTA matches $\hat{x} \le \frac{1}{2}$ and label-swapping TTA matches $\hat{x} > \frac{1}{2}$. Among the $293$ (of $344$) $(\text{model}, \text{pair})$ cases where the two TTAs differ by $|\Delta\rho| > 0.05$, this rule picks the lower-$\rho$ TTA on $288/293$ ($98.3\%$; $312/328 = 95.1\%$ over all non-ties; supplement). Since inference pipelines set one TTA mode per model, thresholding each model's median $\hat{x}$ across pairs (\cref{fig:mirror_spectrum}b) selects the correct TTA on all $32/32$ configurations ($100\%$, worst $\Delta\bar{D} = -0.03$; \cref{fig:mirror_spectrum}c). By contrast, applying standard TTA to every model works on only $18/32$ configurations (dropping per-side Dice by up to $0.80$), applying label-swapping TTA to every model works on only $14/32$ (dropping up to $0.83$), and choosing TTA from the training config still fails on the two BTCV \noflip\ models ($30/32$, losing up to $0.32$; \cref{sec:hidden}). Empirically, the Mirror Probe thus reliably selects the correct flip TTA from the checkpoint alone, without ground-truth labels or training configuration.

\input{fig/hidden_flips}

\subsection{Uncovering Pipeline Anomalies}
\label{sec:hidden}

Beyond separating expected learners, the Mirror Probe can also flag hidden misconfigurations in training. In principle, \noflip\ is supposed to produce a position learner ($\hat{x} \approx 1$), as seen on TotalSeg-MRI and ToothFairy2. Yet on two datasets (BTCV and HaN-Seg), \cref{fig:mirror_spectrum}b reveals anomalous context-learning behavior: on BTCV, both architectures turn out to be pure context learners ($\hat{x} = 0.06$ for nnU-Net and $0.05$ for UNETR++ on kidneys), explaining why label-swapping TTA degraded them in \cref{sec:tta}, while on HaN-Seg, individual pairs likewise cross into the context-learner regime (down to $\hat{x} = 0.41$, alongside residual side errors $\rho = 0.055$; \cref{tab:main_results}). Because \cref{prop:learners} governs learner behavior through the training symmetries, something in the training configuration must still be acting as a kept-label L--R flip.

Taking a closer look into the training configuration explains why only these two datasets are affected: when disabling L--R flips, nnU-Net's built-in option~\cite{isensee2021nnunet} keeps front--back and head--foot flips alongside its default spatial rotations: $\pm 180^\circ$ in-plane on anisotropic scans (BTCV and HaN-Seg), \vs $\pm 30^\circ$ per axis on isotropic 3D patches (TotalSeg-MRI and ToothFairy2). Geometrically, a $\pm 180^\circ$ in-plane rotation paired with a front--back flip accidentally recreates a left--right flip with paired class labels kept unchanged (\cref{fig:hidden_flips}a).

To investigate exactly which augmentations cause this anomaly, we perform an ablation study audited by $\hat{x}$ (\cref{fig:hidden_flips}b). On BTCV, capping in-plane rotation at $\pm 30^\circ$ (while keeping both front--back and head--foot flips) immediately switches nnU-Net ($0.06 \to 0.98$) and UNETR++ ($0.05 \to 0.99$) back into clean position learners. Likewise, keeping $\pm 180^\circ$ rotation while turning off the front--back flip (even with the head--foot flip still active) restores position learning ($\hat{x} = 0.96$ and $0.94$ on kidneys for nnU-Net and UNETR++, $>0.5$ across pairs), confirming that neither rotation nor the head--foot or front--back flip causes the issue alone: only $\pm 180^\circ$ in-plane rotation paired with the front--back flip creates the hidden L--R flip.

This also explains why the same bug affects BTCV and HaN-Seg differently. Because random rotations in $[-180^\circ, 180^\circ]$ land near $180^\circ$ on only part of the training patches, the hidden flip makes spatial position noisy rather than completely useless. On BTCV, neighboring organs (liver \vs spleen) still separate the sides reliably, so the model abandons noisy position and becomes a context learner. On near-symmetric HaN-Seg, however, neighbors cannot tell left from right, so even noisy position remains the better cue---leaving most pairs as position learners, just with extra side errors that capping rotation at $\pm 30^\circ$ removes ($\rho = 0.000$ for both networks).

%% file: fig/mirror_spectrum.tex
\begin{figure*}[t]
\centering
\includegraphics[width=\linewidth]{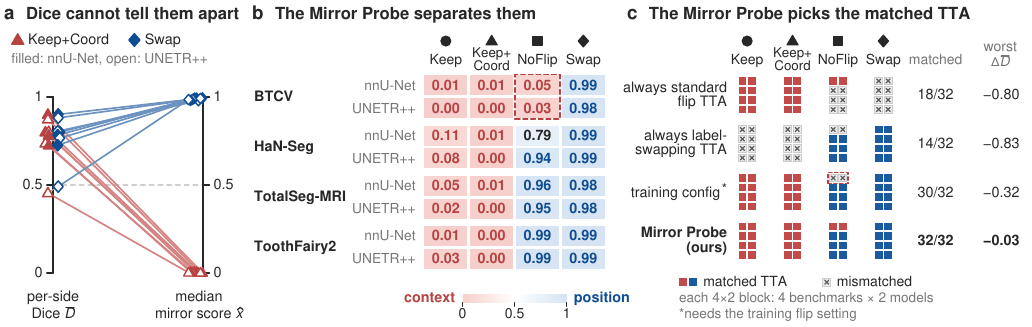}
\caption{\textbf{The Mirror Probe separates context from position learners, even where Dice cannot, and selects the matched flip TTA.} \textbf{(a)} Per-side Dice $\bar{D}$ (left; \cref{tab:main_results}) and median mirror score $\hat{x}$ (right; \cref{eq:mirror}) of \keepcoord\ and \swap: across benchmarks and architectures, both reach matching $\bar{D}$ yet opposite $\hat{x}$. \textbf{(b)} Median $\hat{x}$ across pairs for all $32$ configurations (\keep, \keepcoord: $\hat{x} \le 0.22$ per pair; \swap: $\hat{x} > 0.74$, $> 0.88$ except one pair). Under \noflip, $\hat{x}$ exposes downward drift on HaN-Seg and full inversion into context learners on BTCV ($\hat{x} \le 0.06$, dashed; \cref{sec:hidden}); all $2{,}000$ bootstrap medians stay on their side of $\frac{1}{2}$. \textbf{(c)} Flip TTA selection across all $32$ configurations ($4 \times 2$ block per setting: $4$ benchmarks $\times$ $2$ models; colored = matched, $\times$ = mismatched). Nominal training config (standard TTA for \keep/\keepcoord, label-swapping TTA for \noflip/\swap) needs the flip flag and misroutes both BTCV \noflip\ models (dashed).}
\label{fig:mirror_spectrum}
\end{figure*}

%% file: fig/hidden_flips.tex
\begin{figure}[t]
\centering
\IfFileExists{fig/fig5.pdf}{%
  \includegraphics[width=\linewidth]{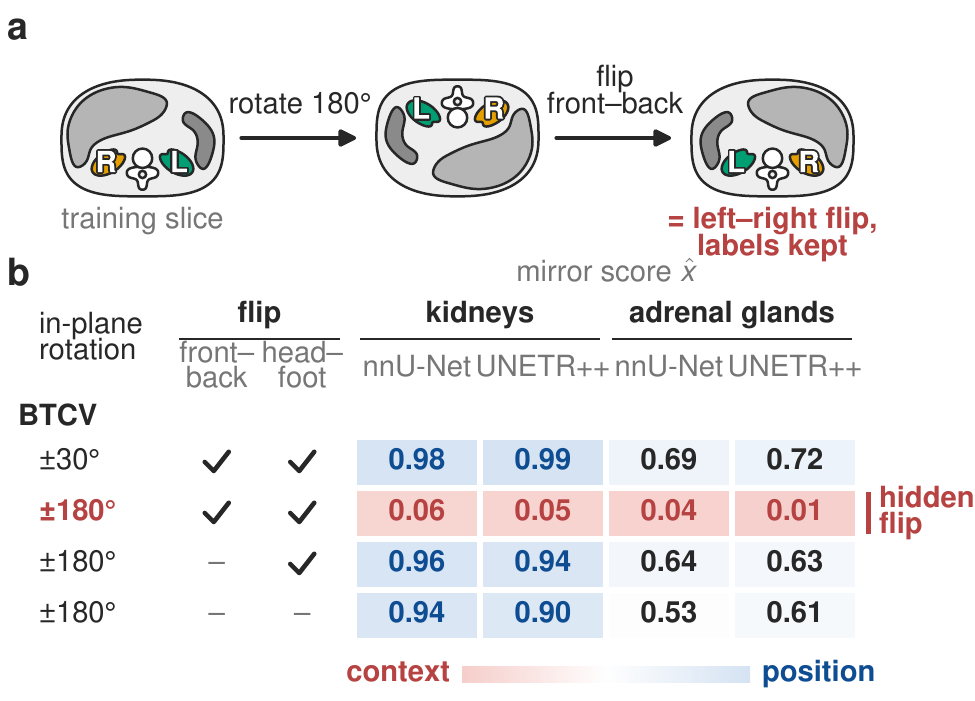}%
}{%
  {\setlength{\fboxsep}{4.5pt}\setlength{\fboxrule}{0.6pt}\scriptsize%
  \fcolorbox{panelborder}{panelbg}{%
    \parbox{\dimexpr\columnwidth-10.2pt\relax}{%
      \textbf{\footnotesize a\ \ Geometric identity of the hidden kept-label flip}\\[2pt]
      \centering
      {\setlength{\fboxsep}{3pt}\fcolorbox{panelborder}{white}{\textbf{R} $\circ$ \textbf{L} (slice)}}
      $\xrightarrow{\text{rot.\ }180^\circ}$
      {\setlength{\fboxsep}{3pt}\fcolorbox{panelborder}{white}{\textbf{L} $\circ$ \textbf{R} (inverted)}}
      $\xrightarrow{\text{flip F--B}}$
      {\setlength{\fboxsep}{3pt}\fcolorbox{ctxcol}{ctxbg}{\textcolor{ctxcol}{\textbf{L} $\circ$ \textbf{R} ($=\mathcal{F}x$, labels kept!)}}}\\[5pt]
      \raggedright\textbf{\footnotesize b\ \ Auditing pipeline ablations with $\hat{x}$ (\texttt{L--R flip = OFF})}\\[2pt]
      {\setlength{\tabcolsep}{1.8pt}\renewcommand{\arraystretch}{1.18}%
      \begin{tabular*}{\linewidth}{@{\extracolsep{\fill}}lccc l@{}}
        \toprule
        Benchmark & Rot. & F--B & H--F & Mirror score $\hat{x}$ (diagnosis) \\
        \midrule
        BTCV & $\pm 30^\circ$ & \cmark & \cmark & \textcolor{poscol}{\textbf{0.98 / 0.99} (Position)} \\
        \textbf{\textcolor{ctxcol}{BTCV (def.)}} & \textbf{$\pm 180^\circ$} & \cmark & \cmark & \textcolor{ctxcol}{\textbf{0.06 / 0.05 (Hidden flip!)}} \\
        BTCV & $\pm 180^\circ$ & -- & \cmark & \textcolor{poscol}{\textbf{0.96 / 0.94} kidney, $>0.5$ all (Pos.)} \\
        BTCV & $\pm 180^\circ$ & -- & -- & \textcolor{poscol}{\textbf{0.94 / 0.90} kidney, $>0.5$ all (Pos.)} \\
        TotalSeg & $30^\circ{\to}180^\circ$ & \cmark & \cmark & \textcolor{warncol}{\textbf{0.98 $\to$ 0.24} (Kidney)} \\
        \bottomrule
      \end{tabular*}}
    }%
  }}%
}
\caption{\textbf{Auditing with the Mirror Probe traces both \noflip\ anomalies to a hidden composite L--R flip.} \textbf{(a)} Rotating an axial slice by $180^\circ$ and flipping it front-to-back mirrors it left-to-right with kept labels. \textbf{(b)} Mirror score $\hat{x}$ of models trained without the L--R flip across rotation ranges and kept flips (BTCV: $24$ patients, $5$ folds; colors as in \cref{fig:mirror_spectrum}b). Only combining $\pm 180^\circ$ rotation with the front--back flip induces context learning.}
\label{fig:hidden_flips}
\end{figure}

%% file: sec/7_discussion.tex
\section{Conclusion and Limitations}
\label{sec:discussion}
\label{sec:conclusion}

In this work, we showed that left--right flips at training and test time cannot be treated as independent defaults. Keeping paired labels under flips forces context learning that fails on symmetric anatomy. Swapping labels or supplying canonical coordinates fixes this, whereas merely disabling the L--R flip can be undone by $\pm 180^\circ$ rotation paired with a front--back flip. At test time, mismatched flip TTA wipes out predictions, but our label-free Mirror Probe ($\hat{x}$) diagnoses checkpoints from a single mirrored pass---selecting the correct TTA on all $32$ configurations and catching hidden flips. As shown in the supplement, the same principles hold in 2D vision for human parsing and COCO pose estimation ($-46$ AP under standard TTA).

\textbf{Limitations.} Our analysis assumes a known reflection axis and paired label map, so unaligned scans or tasks with unknown label correspondences are not directly covered. Because the Mirror Probe is label-free, it tests consistency under reflection rather than anatomical accuracy (a model that systematically swaps left and right still appears consistent), and it cannot separate global body position from local shape. Context and position learners are also idealized endpoints: a single checkpoint can mix behaviors across organs (as on HaN-Seg under \noflip), where one model-wide TTA choice from median $\hat{x}$ cannot match every pair. Finally, thresholding $\hat{x}$ at $\frac{1}{2}$ compares retained side-logit signal rather than Dice directly, so matched flip TTA does not guarantee higher Dice, such as when mirrored scans are out of distribution and hurt detection.

%% file: sec/8_llm_statement.tex
\section*{LLM Usage Statement}
We used Claude (Anthropic; Fable 5.2, Opus 5.5) and Gemini (Google; 4 Carbon) to help optimize figure layout, to polish the writing throughout the paper, and to obtain feedback on a draft of the manuscript. We used Claude (Anthropic; Fable 5, Opus 5, Opus 5.5) for coding assistance in model evaluation. All content was checked by the authors, who take full responsibility for it.